\newif\ifanonymous
\anonymousfalse

\documentclass[letterpaper,10pt,journal,twoside]{IEEEtran}

\usepackage{cite}
\usepackage{amsmath,amssymb}
\usepackage{graphicx}
\usepackage{booktabs}
\usepackage{algorithm}
\usepackage[noend]{algpseudocode}
\usepackage{makecell}
\usepackage{multirow}
\usepackage{pifont}
\usepackage{xspace}
\usepackage{xcolor}
\usepackage{colortbl}                             
\usepackage{url}
\usepackage[protrusion=true,expansion=true]{microtype} 
\makeatletter\providecommand\captionof[1]{\def\@captype{#1}\caption}\makeatother 

\definecolor{chefred}{HTML}{E64B35}
\definecolor{npgnavy}{HTML}{3B5BA9}
\definecolor{npgteal}{HTML}{00A087}
\definecolor{npgpurple}{HTML}{9C6FB6}

\newcommand{\method}{CHEF\xspace}                 
\newcommand{\pifive}{$\pi_{0.5}$\xspace}
\newcommand{\cmark}{\ding{51}}
\newcommand{\xmark}{\ding{55}}
\newcommand{\xmarkg}{\textcolor{black!35}{\ding{55}}}  
\newcommand{\pmark}{(\ding{51})}                  
\newcommand{\na}{--}
\newcommand{\pp}{\,pp\xspace}
\newcommand{\ci}[2]{[$#1$,\,$#2$]}

\algrenewcommand\algorithmicrequire{\textbf{Input:}}

\newcommand{\shorttitle}{No Single Recipe}
\newcommand{\titlelineone}{\textcolor{chefred}{No Single Recipe}: Agentic Configuration Selection}
\newcommand{\titlelinetwo}{for Post-Training Vision-Language-Action Policies}

\newcommand{\titlefont}{\fontsize{16.5}{21}\selectfont\sffamily\bfseries}
\newcommand{\titlelogo}{\IfFileExists{figures/chef_emblem.png}{\begin{tabular}[c]{@{}c@{}}\includegraphics[height=36pt]{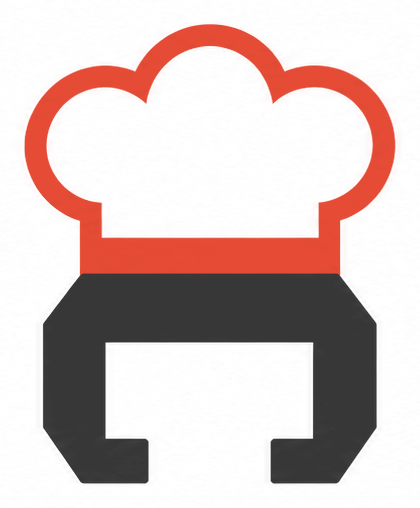}\end{tabular}\hspace{0.45em}}{}}
\title{\titlefont\titlelogo\begin{tabular}[c]{@{}c@{}}\titlefont\titlelineone\\ \titlefont \titlelinetwo\end{tabular}}

\ifanonymous
  \author{\strut}
  \AddToHook{env/table/begin}{\renewcommand{\arraystretch}{1.20}}
  \newcommand{\casefigure}{figures/fig_case_review.pdf}
\else
  \newcommand{\casefigure}{figures/fig_case.pdf}
  \usepackage{tikz}
  \usepackage[hidelinks]{hyperref}
  \hypersetup{pdftitle={\shorttitle: Agentic Configuration Selection for Post-Training Vision-Language-Action Policies},
    pdfauthor={Zirui Li, Yujie Yan, Haoran Xu, Yangang Ren, Ziwei Liu, Chen Lv}}
\newcommand{\linkiconheight}{0.92em}
\newcommand{\ghicon}{\begin{tikzpicture}[x=\linkiconheight,y=\linkiconheight,baseline=0.11em]
  \fill[fill={rgb,1:red,0.1216;green,0.1373;blue,0.1569}]
    (0.433,0.275)..controls(0.301,0.291)and(0.208,0.386)..(0.208,0.509)..controls(0.208,0.559)and(0.226,0.613)..(0.256,0.649)
    ..controls(0.243,0.682)and(0.245,0.752)..(0.26,0.781)..controls(0.3,0.786)and(0.354,0.765)..(0.386,0.736)..controls(0.424,0.748)and(0.464,0.754)..(0.513,0.754)
    ..controls(0.562,0.754)and(0.602,0.748)..(0.638,0.737)..controls(0.669,0.765)and(0.724,0.786)..(0.764,0.781)..controls(0.778,0.754)and(0.78,0.684)..(0.767,0.65)
    ..controls(0.799,0.612)and(0.816,0.561)..(0.816,0.509)..controls(0.816,0.386)and(0.723,0.293)..(0.589,0.276)..controls(0.623,0.254)and(0.646,0.206)..(0.646,0.151)
    --(0.646,0.047)..controls(0.646,0.017)and(0.671,0)..(0.701,0.012)..controls(0.882,0.081)and(1.024,0.262)..(1.024,0.486)
    ..controls(1.024,0.769)and(0.794,1)..(0.511,1)..controls(0.228,1)and(0,0.769)..(0,0.486)..controls(0,0.264)and(0.141,0.08)..(0.331,0.011)
    ..controls(0.358,0.001)and(0.384,0.019)..(0.384,0.046)--(0.384,0.126)..controls(0.3688,0.1197)and(0.3525,0.1163)..(0.336,0.1161)
    ..controls(0.27,0.1161)and(0.231,0.152)..(0.203,0.219)..controls(0.192,0.2461)and(0.18,0.2621)..(0.157,0.265)..controls(0.145,0.2661)and(0.141,0.271)..(0.141,0.2771)
    ..controls(0.141,0.2891)and(0.161,0.298)..(0.181,0.298)..controls(0.21,0.298)and(0.235,0.28)..(0.261,0.243)..controls(0.281,0.2141)and(0.302,0.2011)..(0.327,0.2011)
    ..controls(0.352,0.2011)and(0.368,0.2101)..(0.391,0.2331)..controls(0.408,0.25)and(0.421,0.265)..(0.433,0.2751);
  \pgfresetboundingbox\useasboundingbox (0,0) rectangle (1.024,1);
\end{tikzpicture}}
\newcommand{\hficon}{\begin{tikzpicture}[x=\linkiconheight,y=\linkiconheight,baseline=0.11em]
  \fill[fill={rgb,1:red,1.0000;green,0.8235;blue,0.1176}]
    (0.5418,0.0957)..controls(0.778,0.0957)and(0.9694,0.2871)..(0.9694,0.5233)..controls(0.9694,0.7594)and(0.778,0.9508)..(0.5418,0.9508)
    ..controls(0.3057,0.9508)and(0.1143,0.7594)..(0.1143,0.5233)..controls(0.1143,0.2871)and(0.3057,0.0957)..(0.5418,0.0957)--cycle;
  \fill[fill={rgb,1:red,1.0000;green,0.6157;blue,0.0431}]
    (0.9694,0.5233)..controls(0.9694,0.7594)and(0.778,0.9508)..(0.5418,0.9508)..controls(0.3057,0.9508)and(0.1143,0.7594)..(0.1143,0.5233)
    ..controls(0.1143,0.2871)and(0.3057,0.0957)..(0.5418,0.0957)..controls(0.778,0.0957)and(0.9694,0.2871)..(0.9694,0.5233)--cycle
    (0.0651,0.5233)..controls(0.0651,0.7866)and(0.2785,1)..(0.5418,1)..controls(0.8051,1)and(1.0186,0.7866)..(1.0186,0.5233)
    ..controls(1.0186,0.26)and(0.8051,0.0465)..(0.5418,0.0465)..controls(0.2785,0.0465)and(0.0651,0.26)..(0.0651,0.5233)--cycle;
  \fill[fill={rgb,1:red,0.2275;green,0.2314;blue,0.2706}]
    (0.6807,0.6395)..controls(0.6965,0.6341)and(0.7026,0.6019)..(0.7185,0.6102)..controls(0.7485,0.6262)and(0.7599,0.6634)..(0.744,0.6934)
    ..controls(0.7281,0.7234)and(0.6908,0.7348)..(0.6608,0.7189)..controls(0.6308,0.703)and(0.6194,0.6657)..(0.6353,0.6357)..controls(0.6428,0.6216)and(0.6667,0.6446)..(0.6809,0.6396)
    --(0.6807,0.6395)--cycle(0.391,0.6395)
    ..controls(0.3752,0.6341)and(0.369,0.6019)..(0.3532,0.6102)..controls(0.3232,0.6262)and(0.3118,0.6634)..(0.3277,0.6934)..controls(0.3437,0.7234)and(0.3809,0.7348)..(0.4109,0.7189)
    ..controls(0.4409,0.703)and(0.4523,0.6657)..(0.4364,0.6357)..controls(0.4289,0.6216)and(0.4049,0.6446)..(0.3909,0.6396)--(0.391,0.6395)
    --cycle;
  \fill[fill={rgb,1:red,1.0000;green,0.1961;blue,0.2392}]
    (0.5388,0.3444)..controls(0.6597,0.3444)and(0.6987,0.4521)..(0.6987,0.5075)..controls(0.6987,0.5363)and(0.6794,0.5272)..(0.6484,0.5119)
    ..controls(0.6197,0.4978)and(0.5812,0.4782)..(0.5389,0.4782)..controls(0.4504,0.4782)and(0.3789,0.5629)..(0.3789,0.5075)..controls(0.3789,0.4521)and(0.4178,0.3444)..(0.5389,0.3444)
    --(0.5388,0.3444)--cycle;
  \fill[fill={rgb,1:red,0.2275;green,0.2314;blue,0.2706},even odd rule]
    (0.4461,0.3725)..controls(0.4592,0.3992)and(0.4829,0.4192)..(0.5113,0.4278)..controls(0.5162,0.4293)and(0.5213,0.4208)..(0.5266,0.412)
    ..controls(0.5315,0.4037)and(0.5367,0.3952)..(0.5418,0.3952)..controls(0.5474,0.3952)and(0.5529,0.4035)..(0.5582,0.4118)..controls(0.5637,0.4204)and(0.5691,0.4288)..(0.5744,0.4272)
    ..controls(0.6009,0.4188)and(0.6229,0.4004)..(0.6359,0.3759)..controls(0.6818,0.412)and(0.6987,0.4711)..(0.6987,0.5075)..controls(0.6987,0.5363)and(0.6794,0.5272)..(0.6484,0.5119)
    --(0.6467,0.5111)..controls(0.6182,0.4969)and(0.5803,0.4782)..(0.5388,0.4782)..controls(0.4972,0.4782)and(0.4594,0.4969)..(0.4309,0.5111)
    ..controls(0.3989,0.5269)and(0.3788,0.5369)..(0.3788,0.5075)..controls(0.3788,0.47)and(0.3968,0.4083)..(0.4461,0.3725)--(0.4461,0.3725)
    --cycle;
  \fill[fill={rgb,1:red,1.0000;green,0.6157;blue,0.0431}]
    (0.831,0.5817)..controls(0.853,0.5817)and(0.8709,0.5996)..(0.8709,0.6217)..controls(0.8709,0.6438)and(0.853,0.6617)..(0.831,0.6617)
    ..controls(0.8089,0.6617)and(0.791,0.6438)..(0.791,0.6217)..controls(0.791,0.5996)and(0.8089,0.5817)..(0.831,0.5817)--cycle
    (0.2589,0.5817)..controls(0.2809,0.5817)and(0.2988,0.5996)..(0.2988,0.6217)..controls(0.2988,0.6438)and(0.2809,0.6617)..(0.2589,0.6617)
    ..controls(0.2368,0.6617)and(0.2189,0.6438)..(0.2189,0.6217)..controls(0.2189,0.5996)and(0.2368,0.5817)..(0.2589,0.5817)--cycle
    (0.1766,0.4464)..controls(0.1566,0.4464)and(0.1389,0.4382)..(0.1265,0.4234)..controls(0.1159,0.4103)and(0.1101,0.3939)..(0.1101,0.3771)
    ..controls(0.1024,0.3794)and(0.0943,0.3807)..(0.0862,0.3808)..controls(0.0672,0.3808)and(0.05,0.3735)..(0.0378,0.3604)..controls(0.0154,0.3372)and(0.0114,0.3019)..(0.0279,0.2742)
    ..controls(0.017,0.2653)and(0.0093,0.2532)..(0.0059,0.2395)..controls(0.003,0.2285)and(0,0.2051)..(0.0157,0.1812)..controls(0.0037,0.1628)and(0.002,0.1395)..(0.0112,0.1195)
    ..controls(0.0237,0.0909)and(0.0551,0.0685)..(0.116,0.0444)..controls(0.1538,0.0294)and(0.1885,0.0198)..(0.1887,0.0197)..controls(0.2326,0.0075)and(0.2777,0.0009)..(0.3232,0)
    ..controls(0.3953,0)and(0.4469,0.0221)..(0.4765,0.0657)..controls(0.5242,0.1357)and(0.5175,0.1998)..(0.4556,0.2616)..controls(0.4215,0.2958)and(0.3987,0.3461)..(0.3941,0.3572)
    ..controls(0.3845,0.3899)and(0.3591,0.4263)..(0.3172,0.4263)..controls(0.2945,0.4259)and(0.2735,0.4147)..(0.2606,0.396)..controls(0.2483,0.4115)and(0.2362,0.4237)..(0.2254,0.4307)
    ..controls(0.2109,0.4405)and(0.194,0.4459)..(0.1766,0.4464)--cycle(0.1766,0.3971)
    ..controls(0.1828,0.3971)and(0.1906,0.3944)..(0.1989,0.3891)..controls(0.2253,0.3724)and(0.2758,0.2854)..(0.2944,0.2516)..controls(0.3006,0.2403)and(0.3113,0.2355)..(0.3207,0.2355)
    ..controls(0.3398,0.2355)and(0.3546,0.2543)..(0.3226,0.2783)..controls(0.2744,0.3143)and(0.2912,0.3733)..(0.3142,0.3768)..controls(0.3152,0.3771)and(0.3163,0.3771)..(0.3172,0.3771)
    ..controls(0.3381,0.3771)and(0.3473,0.341)..(0.3473,0.341)..controls(0.3473,0.341)and(0.3744,0.2731)..(0.4209,0.2266)..controls(0.4673,0.1802)and(0.4697,0.143)..(0.4359,0.0934)
    ..controls(0.4128,0.0595)and(0.3686,0.0493)..(0.3232,0.0493)..controls(0.2763,0.0493)and(0.2281,0.0604)..(0.2012,0.0673)..controls(0.1998,0.0677)and(0.0357,0.1141)..(0.0565,0.1534)
    ..controls(0.0599,0.1601)and(0.0657,0.1628)..(0.073,0.1628)..controls(0.1022,0.1628)and(0.1554,0.1192)..(0.1784,0.1192)..controls(0.1834,0.1192)and(0.187,0.1213)..(0.1886,0.1266)
    ..controls(0.1983,0.1617)and(0.0402,0.1764)..(0.0535,0.2271)..controls(0.056,0.2361)and(0.0623,0.2397)..(0.0712,0.2397)..controls(0.1099,0.2397)and(0.1967,0.1716)..(0.2149,0.1716)
    ..controls(0.2163,0.1716)and(0.2174,0.172)..(0.2179,0.1729)..controls(0.227,0.1876)and(0.2219,0.198)..(0.1576,0.2368)..controls(0.0935,0.2757)and(0.0484,0.2991)..(0.0739,0.327)
    ..controls(0.0769,0.3302)and(0.0811,0.3317)..(0.0862,0.3317)..controls(0.1252,0.3317)and(0.2174,0.2478)..(0.2174,0.2478)..controls(0.2174,0.2478)and(0.2422,0.2219)..(0.2574,0.2219)
    ..controls(0.2608,0.2219)and(0.2638,0.2232)..(0.2657,0.2266)..controls(0.2763,0.2446)and(0.1666,0.3278)..(0.1604,0.3621)..controls(0.1562,0.3855)and(0.1634,0.3971)..(0.1766,0.3971)
    --(0.1766,0.3971)--cycle;
  \fill[fill={rgb,1:red,1.0000;green,0.8235;blue,0.1176}]
    (0.4359,0.0934)..controls(0.4697,0.1431)and(0.4673,0.1804)..(0.4209,0.2267)..controls(0.3744,0.2731)and(0.3473,0.3412)..(0.3473,0.3412)
    ..controls(0.3473,0.3412)and(0.3372,0.3805)..(0.3142,0.3768)..controls(0.2912,0.3732)and(0.2744,0.3143)..(0.3226,0.2783)..controls(0.3707,0.2422)and(0.313,0.2178)..(0.2944,0.2516)
    ..controls(0.276,0.2854)and(0.2253,0.3724)..(0.1989,0.3891)..controls(0.1727,0.4058)and(0.1543,0.3965)..(0.1604,0.3621)..controls(0.1666,0.3278)and(0.2765,0.2446)..(0.2657,0.2267)
    ..controls(0.255,0.2087)and(0.2174,0.2478)..(0.2174,0.2478)..controls(0.2174,0.2478)and(0.0997,0.3549)..(0.0739,0.327)..controls(0.0484,0.2991)and(0.0935,0.2757)..(0.1576,0.2368)
    ..controls(0.2219,0.198)and(0.227,0.1876)..(0.2179,0.1729)..controls(0.2087,0.1581)and(0.0668,0.2778)..(0.0535,0.227)..controls(0.0402,0.1764)and(0.1983,0.1618)..(0.1886,0.1267)
    ..controls(0.1788,0.0917)and(0.0771,0.1929)..(0.0565,0.1535)..controls(0.0356,0.1141)and(0.1998,0.0677)..(0.2012,0.0673)..controls(0.2541,0.0535)and(0.3888,0.0244)..(0.4359,0.0934)
    --cycle;
  \fill[fill={rgb,1:red,1.0000;green,0.6157;blue,0.0431}]
    (0.9133,0.4464)..controls(0.9332,0.4464)and(0.951,0.4382)..(0.9633,0.4234)..controls(0.9739,0.4103)and(0.9797,0.3939)..(0.9797,0.3771)
    ..controls(0.9875,0.3794)and(0.9956,0.3807)..(1.0037,0.3808)..controls(1.0228,0.3808)and(1.04,0.3735)..(1.0522,0.3604)..controls(1.0745,0.3372)and(1.0785,0.3019)..(1.062,0.2742)
    ..controls(1.0729,0.2653)and(1.0805,0.2532)..(1.0839,0.2395)..controls(1.0869,0.2285)and(1.0898,0.2051)..(1.0741,0.1812)..controls(1.0861,0.1628)and(1.0878,0.1395)..(1.0786,0.1195)
    ..controls(1.0661,0.0909)and(1.0347,0.0685)..(0.9739,0.0444)..controls(0.936,0.0294)and(0.9013,0.0198)..(0.9011,0.0197)..controls(0.8573,0.0075)and(0.8121,0.0009)..(0.7666,0)
    ..controls(0.6945,0)and(0.643,0.0221)..(0.6133,0.0657)..controls(0.5656,0.1357)and(0.5723,0.1998)..(0.6342,0.2616)..controls(0.6684,0.2958)and(0.6912,0.3461)..(0.6959,0.3572)
    ..controls(0.7055,0.3899)and(0.7307,0.4263)..(0.7726,0.4263)..controls(0.7953,0.4259)and(0.8164,0.4147)..(0.8292,0.396)..controls(0.8415,0.4115)and(0.8536,0.4237)..(0.8645,0.4307)
    ..controls(0.879,0.4405)and(0.8959,0.4459)..(0.9133,0.4464)--cycle(0.9133,0.3971)
    ..controls(0.907,0.3971)and(0.8994,0.3944)..(0.8909,0.3891)..controls(0.8647,0.3724)and(0.814,0.2854)..(0.7954,0.2516)..controls(0.7903,0.2418)and(0.7802,0.2356)..(0.7691,0.2355)
    ..controls(0.7501,0.2355)and(0.7352,0.2543)..(0.7673,0.2783)..controls(0.8155,0.3143)and(0.7986,0.3733)..(0.7756,0.3768)..controls(0.7746,0.377)and(0.7736,0.3771)..(0.7726,0.3771)
    ..controls(0.7517,0.3771)and(0.7425,0.341)..(0.7425,0.341)..controls(0.7425,0.341)and(0.7154,0.2731)..(0.669,0.2266)..controls(0.6225,0.1802)and(0.6201,0.143)..(0.654,0.0934)
    ..controls(0.677,0.0595)and(0.7213,0.0493)..(0.7666,0.0493)..controls(0.8136,0.0493)and(0.8617,0.0604)..(0.8888,0.0673)..controls(0.89,0.0677)and(1.0543,0.1141)..(1.0335,0.1534)
    ..controls(1.0299,0.1601)and(1.0242,0.1628)..(1.017,0.1628)..controls(0.9877,0.1628)and(0.9344,0.1192)..(0.9115,0.1192)..controls(0.9064,0.1192)and(0.9028,0.1213)..(0.9013,0.1266)
    ..controls(0.8915,0.1617)and(1.0496,0.1764)..(1.0363,0.2271)..controls(1.034,0.2361)and(1.0277,0.2397)..(1.0186,0.2397)..controls(0.9799,0.2397)and(0.8931,0.1716)..(0.8749,0.1716)
    ..controls(0.8736,0.1716)and(0.8725,0.172)..(0.872,0.1729)..controls(0.8629,0.1876)and(0.8679,0.198)..(0.9321,0.2368)..controls(0.9964,0.2757)and(1.0416,0.2991)..(1.0157,0.327)
    ..controls(1.0129,0.3302)and(1.0087,0.3317)..(1.0037,0.3317)..controls(0.9646,0.3317)and(0.8724,0.2478)..(0.8724,0.2478)..controls(0.8724,0.2478)and(0.8476,0.2219)..(0.8326,0.2219)
    ..controls(0.8291,0.2218)and(0.8259,0.2236)..(0.8242,0.2266)..controls(0.8135,0.2446)and(0.9232,0.3278)..(0.9294,0.3621)..controls(0.9336,0.3855)and(0.9264,0.3971)..(0.9133,0.3971)
    --(0.9133,0.3971)--cycle;
  \fill[fill={rgb,1:red,1.0000;green,0.8235;blue,0.1176}]
    (0.654,0.0934)..controls(0.6202,0.1431)and(0.6225,0.1804)..(0.669,0.2267)..controls(0.7154,0.2731)and(0.7425,0.3412)..(0.7425,0.3412)
    ..controls(0.7425,0.3412)and(0.7526,0.3805)..(0.7757,0.3768)..controls(0.7986,0.3732)and(0.8155,0.3143)..(0.7673,0.2783)..controls(0.7191,0.2422)and(0.7769,0.2178)..(0.7954,0.2516)
    ..controls(0.814,0.2854)and(0.8647,0.3724)..(0.8909,0.3891)..controls(0.9171,0.4058)and(0.9357,0.3965)..(0.9294,0.3621)..controls(0.9232,0.3278)and(0.8135,0.2446)..(0.8242,0.2267)
    ..controls(0.8348,0.2087)and(0.8724,0.2478)..(0.8724,0.2478)..controls(0.8724,0.2478)and(0.9903,0.3549)..(1.0159,0.327)..controls(1.0415,0.2991)and(0.9964,0.2757)..(0.9322,0.2368)
    ..controls(0.8679,0.198)and(0.8629,0.1876)..(0.8719,0.1729)..controls(0.8812,0.1581)and(1.023,0.2778)..(1.0363,0.227)..controls(1.0496,0.1764)and(0.8916,0.1618)..(0.9013,0.1267)
    ..controls(0.9112,0.0917)and(1.0127,0.1929)..(1.0335,0.1535)..controls(1.0543,0.1141)and(0.8901,0.0677)..(0.8888,0.0673)..controls(0.8358,0.0535)and(0.701,0.0244)..(0.654,0.0934)
    --(0.654,0.0934)--cycle;
  \pgfresetboundingbox\useasboundingbox (0,0) rectangle (1.0898,1);
\end{tikzpicture}}
\newcommand{\globeicon}{\begin{tikzpicture}[x=\linkiconheight,y=\linkiconheight,baseline=0.11em]
  \fill[fill={rgb,1:red,0.1216;green,0.1373;blue,0.1569}]
    (0.5,1)..controls(0.7761,1)and(1,0.7761)..(1,0.5)..controls(1,0.2239)and(0.7761,0)..(0.5,0)
    ..controls(0.2239,0)and(0,0.2239)..(0,0.5)..controls(0,0.7761)and(0.2239,1)..(0.5,1)--cycle
    (0.6473,0.5227)--(0.6473,0.5228)..controls(0.6428,0.6459)and(0.6022,0.7457)..(0.5614,0.816)
    ..controls(0.544,0.8461)and(0.5242,0.8747)..(0.5021,0.9015)--(0.5,0.9041)--(0.4979,0.9014)
    ..controls(0.4818,0.8821)and(0.4602,0.8532)..(0.4386,0.816)..controls(0.3978,0.7456)and(0.3572,0.6458)..(0.3527,0.5227)--(0.6473,0.5227)
    --cycle(0.0688,0.5227)--(0.2845,0.5227)
    ..controls(0.289,0.6608)and(0.3345,0.7723)..(0.3796,0.8502)..controls(0.3973,0.8807)and(0.415,0.9062)..(0.4305,0.9262)..controls(0.2323,0.8941)and(0.0794,0.7273)..(0.0688,0.5227)
    --cycle(0.9312,0.5227)..controls(0.9206,0.7273)and(0.7677,0.8941)..(0.5695,0.9262)
    ..controls(0.585,0.9062)and(0.6027,0.8807)..(0.6204,0.8502)..controls(0.6655,0.7723)and(0.711,0.6608)..(0.7155,0.5227)--(0.9312,0.5227)
    --cycle(0.354,0.4545)..controls(0.3622,0.3419)and(0.4003,0.25)..(0.4386,0.184)
    ..controls(0.456,0.1539)and(0.4758,0.1253)..(0.4979,0.0985)--(0.5,0.0959)--(0.5021,0.0986)
    ..controls(0.5182,0.1179)and(0.5398,0.1468)..(0.5614,0.184)..controls(0.5997,0.25)and(0.6377,0.3418)..(0.646,0.4545)--(0.354,0.4545)
    --cycle(0.2856,0.4545)--(0.0705,0.4545)
    ..controls(0.0911,0.2611)and(0.2384,0.1052)..(0.4305,0.0738)..controls(0.4119,0.098)and(0.3949,0.1234)..(0.3796,0.1498)..controls(0.337,0.2234)and(0.2941,0.327)..(0.2856,0.4545)
    --(0.2856,0.4545)--cycle(0.7144,0.4545)
    ..controls(0.706,0.327)and(0.663,0.2234)..(0.6204,0.1498)..controls(0.6027,0.1193)and(0.585,0.0938)..(0.5696,0.0738)..controls(0.7616,0.1052)and(0.9089,0.2611)..(0.9294,0.4545)
    --(0.7144,0.4545)--cycle;
  \pgfresetboundingbox\useasboundingbox (0,0) rectangle (1,1);
\end{tikzpicture}}

  \newcommand{\linkline}{{\small\ghicon~\href{https://github.com/lzrbit/chef}{GitHub}\qquad
    \hficon~\href{https://huggingface.co/datasets/lzrbit/chef}{Hugging Face}\qquad
    \globeicon~\href{https://lzrbit.github.io/chef/}{Website}}}
  \author{Zirui~Li$^{1,*}$, Yujie~Yan$^{1,*}$, Haoran~Xu$^{1,*}$, Yangang~Ren$^{1}$, Ziwei~Liu$^{2}$, and Chen~Lv$^{1}$\\[3pt]
  \linkline%
  \thanks{This work was supported by the Nanyang Technological University (NTU) AI-for-X Postdoctoral Fellowship of the National Research Foundation (NRF) under Grant 026374-00006. \textit{(Corresponding authors: Ziwei Liu and Chen Lv.)}}%
  \thanks{$^{1}$Zirui Li, Yujie Yan, Haoran Xu, Yangang Ren, and Chen Lv are with the School of Mechanical and Aerospace Engineering, Nanyang Technological University, Singapore 639798.}%
  \thanks{$^{2}$Ziwei Liu is with S-Lab, College of Computing and Data Science, Nanyang Technological University, Singapore 637335.}%
  \thanks{$^{*}$Equal contribution.}}
\fi

\newcommand{\teasercaption}{With naive supervised fine-tuning (SFT), \pifive learns a new task but forgets an old one. In \method, a large language model (LLM) agent proposes configurations and a fixed rule selects one using model-based estimates. Success rates are averaged over three tasks.}

\makeatletter
\let\@oldmaketitle\@maketitle
\renewcommand{\@maketitle}{\@oldmaketitle
  \begin{center}
  \vspace{2pt}
  \includegraphics[width=\textwidth]{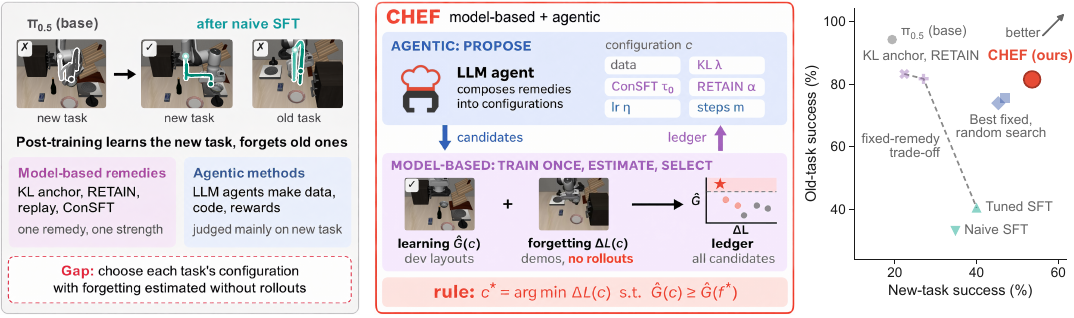}\par
  \setcounter{figure}{0}
  \captionof{figure}[]{\teasercaption}
  \label{fig:teaser}
  \end{center}}
\makeatother

\begin{document}
\bstctlcite{IEEEexample:BSTcontrol}
\maketitle

\begin{abstract}
Supervised post-training can teach a generalist vision-language-action (VLA) policy a new task at the cost of prior skills. We present \method, to our knowledge the first agentic method to select post-training configurations for generalist VLA policies by estimating forgetting without rollouts. For each task, a large language model (LLM) agent proposes how to combine and tune remedies for forgetting. A fixed rule keeps candidates that match or exceed the best fixed remedy's success on development layouts. It then selects the one with the smallest rise in flow-matching loss on stored demonstrations of prior tasks. Our preregistered tests used \pifive fine-tuned on LIBERO and data from repair programs written by a coding agent. Fixed remedies ranked differently across the three object-swap tasks. On average, \method learned more and forgot less than naive fine-tuning. Against the best fixed remedy and random search, \method achieved non-inferior learning and higher retention at about a third of random search's probe compute. \method's per-task settings also improved sequential learning over naive fine-tuning, whereas a single recipe distilled from them yielded little learning on three new tasks.

\end{abstract}


\section{Introduction}
\label{sec:intro}

\IEEEPARstart{G}{eneralist} vision-language-action (VLA) policies~\cite{openvla,pi0,pi05} solve many manipulation tasks out of the box but often fail on variants outside their training data: when objects in a familiar LIBERO~\cite{libero} scene swap places, a \pifive policy fine-tuned on LIBERO succeeds far less often~\cite{liberopro}. Supervised post-training on data from the new task repairs the variant but erodes skills the policy already has~\cite{failpointx,retain}, and updates of learned driving planners after deployment do not measurably improve on the deployed planner in closed loop~\cite{continualdrive}. In our setting, naive fine-tuning of \pifive on three perturbed LIBERO tasks raises new-task success by 15 percentage points (pp) but lowers retained-task success by 61\pp (Fig.~\ref{fig:teaser}).

Two families of methods address this problem. We call a remedy or an estimate \emph{model-based} when it acts on, or is computed from, the policy model itself. Model-based remedies change how the policy is trained: they replay self-generated data~\cite{selfdemo}, anchor the policy's outputs to the base policy~\cite{lwf}, down-weight samples that demand large changes~\cite{consft}, or interpolate its weights toward the base~\cite{retain}, each at one strength, preset or tuned per task. In our experiments, the remedies that forget least barely learn the new task, and the remedy that balances the two best differs by task (Table~\ref{tab:configs}). \emph{Agentic methods} let language-model agents adapt the learning process to each task: they generate corrective data~\cite{harnesspai,insight}, design rewards~\cite{eureka}, write training programs~\cite{enpire,coda}, or tune training pipelines~\cite{agenthpo,lamdagent}. They judge the outcome mainly by new-task success; some also evaluate retained capabilities, by rollouts of the trained policy~\cite{insight,coda} or, for language models, by benchmarks in each candidate's score~\cite{lamdagent}. Rollouts on every retained task are costly, especially on hardware, where each needs its own resets.

The two families are complementary. Remedies offer known mechanisms against forgetting, and the policy's own training loss offers a cheap signal of it. Agents adapt to each task and can reason about mechanisms and costs. Fusing models and agents has made driving systems more capable at run time~\cite{rosedrive,agentmot}. We bring this model+agentic paradigm to post-training as \emph{agentic configuration selection} and present \method (Choosing configurations from Held-out learning and Estimated Forgetting), which works like a chef who composes a recipe for each dish and tastes it before serving. An LLM agent composes candidate configurations from remedies, learning rates, and training lengths. Each candidate is trained at most once. We use two model-based estimates of learning (success on development layouts) and forgetting (change in flow-matching loss on retained-task demonstrations). A fixed rule then selects the least-forgetting candidate among those that learn at least as well as the best fixed remedy. Proposing and scoring candidates in a loop follows agent-driven tuning~\cite{eureka,agenthpo,lamdagent}. To our knowledge, \method is the first agentic configuration selection method for post-training generalist VLA policies that estimates forgetting without rollouts (Table~\ref{tab:related}).

In \method, the agent decides where to look, and the estimates and the rule decide what to keep. Three benefits follow: forgetting is estimated for every candidate by one forward pass per stored sample, without a simulator or a robot; the selection is auditable, since the released ledger of estimates determines the choice; and the agent can exploit the structure of the configuration space, for example by rescaling the weight interpolation of an existing adapter instead of retraining.

We evaluate \method in a preregistered study with \pifive on perturbed LIBERO tasks. Our contributions are:
\begin{enumerate}
  \item A formulation of post-training as per-task configuration selection under a learning constraint. An agent proposes candidates, and a fixed rule selects one using a learning estimate and a rollout-free estimate of forgetting.
  \item \method, a model+agentic instance of this formulation for flow-matching VLA policies, whose configuration space composes established remedies and whose agent reads the ledger, the rule, and the cost of each kind of proposal.
  \item Preregistered evidence: \method learns more and forgets less than naive fine-tuning; against the best fixed remedy and random search, its learning is non-inferior and it forgets less, at about a third of the random search's probe compute; its configurations also improve sequential learning over naive fine-tuning, whereas a single recipe distilled from them barely learns new tasks.
\end{enumerate}

\section{Related Work}
\label{sec:related}

\subsection{Model-Based Remedies for Forgetting}
Training a VLM into a VLA degrades its vision-language abilities~\cite{vlm2vla}, and fine-tuning a generalist policy degrades its earlier skills~\cite{crlvla,retain}. Offline post-training of \pifive on human takeovers improves recovery from failures but, in an exploratory evaluation, lowers success from nominal starts~\cite{failpointx}. Remedies change the training itself: replay of self-generated data~\cite{selfdemo}, continual training recipes~\cite{crlvla}, anchoring of the policy's outputs~\cite{lwf}, conservative sample weighting~\cite{consft}, and interpolation of its weights toward the base~\cite{retain}. Low-rank adapters~\cite{lora} train few parameters and make such interpolation cheap. \method combines remedies per task and selects their strengths by estimated forgetting under a learning floor.

\begin{table}[t]
  \caption{Model-based, agentic, and model+agentic approaches}
  \label{tab:related}
  \centering
  \scriptsize
  \setlength{\tabcolsep}{0pt}
  \begin{tabular*}{\columnwidth}{@{\extracolsep{\fill}}l l l c c@{}}
    \toprule
    Method & Agent decides & Acts on & \makecell{Per-task\\config.} & \makecell{Rollout-free\\forgetting est.} \\
    \midrule
    \multicolumn{5}{@{}l}{\emph{Model-based remedies}} \\
    KL anchor (LwF)~\cite{lwf}      & \na                       & training      & \xmarkg & \xmarkg$^{a}$ \\
    ConSFT~\cite{consft}            & \na                       & training      & \pmark  & \xmarkg$^{a}$ \\
    RETAIN~\cite{retain}            & \na                       & weights       & \pmark  & \xmarkg$^{a}$ \\
    \multicolumn{5}{@{}l}{\emph{Agentic methods}} \\
    HarnessPAI~\cite{harnesspai}    & task programs             & run time, data & \xmarkg & \xmarkg \\
    InSight~\cite{insight}          & skill primitives          & data          & \xmarkg & \xmarkg$^{a}$ \\
    CoDA~\cite{coda}                & scenes, training programs & data, training & \pmark & \xmarkg$^{a}$ \\
    ENPIRE~\cite{enpire}            & training code             & training$^{b}$ & \cmark & \xmarkg \\
    AgentHPO~\cite{agenthpo}        & hyperparameters           & training      & \cmark  & \na \\
    LaMDAgent~\cite{lamdagent}      & post-training pipelines   & data, weights & \cmark  & \xmarkg$^{a}$ \\
    \multicolumn{5}{@{}l}{\emph{Model+agentic systems}} \\
    ROSE-Drive~\cite{rosedrive}     & tasks, skills, scheduling & run time      & \na     & \na \\
    AgentMoT~\cite{agentmot}        & pathways, skills          & run time      & \na     & \na \\
    \midrule
    \rlap{\color{chefred!8}\rule[-\arraystretch\dp\strutbox]{\columnwidth}{\dimexpr\arraystretch\ht\strutbox+\arraystretch\dp\strutbox\relax}}
    \textbf{\method (ours)}         & \textbf{training configuration} & training & \cmark & \cmark$^{c}$ \\
    \bottomrule
  \end{tabular*}

  \vspace{2pt}
  \parbox{\columnwidth}{\scriptsize \pmark: partly (ConSFT, RETAIN: strength only; CoDA: per subgoal). \na: not applicable. $^{a}$Evaluates retention of the trained policy or model. $^{b}$Of task-specific policies. $^{c}$Per candidate, from the training loss.}
\end{table}

\subsection{Agentic Methods for Robot Learning}
Language-model agents and harnesses increasingly drive robot learning: they design rewards~\cite{eureka}, evolve run-time programs over action primitives~\cite{harnesspai}, generate corrective data for VLA post-training~\cite{harnesspai,insight}, write training code~\cite{enpire}, and co-evolve data engines with training programs~\cite{coda}. Beyond robotics, LLM agents propose hyperparameters~\cite{agenthpo} and post-training pipelines of language models~\cite{lamdagent}, while random search~\cite{bergstra2012random} remains a strong baseline for such optimization. These methods decide what the policy learns from, or how; CoDA~\cite{coda} is concurrent with our work. \method minimizes estimated forgetting under a learning constraint, and we compare its agent with random proposals under the same rule.

\subsection{Model+Agentic Systems}
Recent driving systems combine agents with learned models at run time: ROSE-Drive~\cite{rosedrive} orchestrates frozen driving models, skills, and tools and refines the orchestration offline, and AgentMoT~\cite{agentmot} builds agent reasoning and scheduling into a mixture-of-transformers that routes among computation pathways. \method fuses the two for post-training: an agent proposes configurations, and model-based estimates select one.

\section{Problem Formulation}
\label{sec:formulation}

\textbf{Post-training.} Let $\pi_\theta$ be a VLA policy with base parameters $\theta_0$. A new task $\mathcal{T}$ comes with training data $\mathcal{D}$, and the policy should keep its skills on $K$ retained tasks $\mathcal{T}_1,\dots,\mathcal{T}_K$, for which stored demonstrations $\mathcal{D}_{\mathrm{ret}}$ are available. A post-training configuration $c$ from a space $\mathcal{C}$ fixes every choice that turns $\theta_0$ and $\mathcal{D}$ into adapted parameters,
\begin{equation}
  \theta_c = \mathcal{A}(\theta_0, \mathcal{D};\, c, \xi),
  \label{eq:train}
\end{equation}
where the training procedure $\mathcal{A}$ comprises the data mixture, the optimizer, the regularizers, and any post hoc weight interpolation, and $\xi$ is the random seed.

\textbf{Learning and retention.} Let $S(\theta; \mathcal{T}, \mathcal{X})$ be the success rate of $\pi_\theta$ on task $\mathcal{T}$ from initial states $\mathcal{X}$. Learning is the gain on held-out test states $\mathcal{X}_{\mathrm{test}}$ of the new task, and retention is the mean change on the retained tasks, each from its own initial states $\mathcal{X}_k$:
\begin{align}
  G(c) &= \mathbb{E}_{\xi}\big[S(\theta_c; \mathcal{T}, \mathcal{X}_{\mathrm{test}})\big] - S(\theta_0; \mathcal{T}, \mathcal{X}_{\mathrm{test}}), \label{eq:learning}\\
  R(c) &= \frac{1}{K}\sum_{k=1}^{K} \Big(\mathbb{E}_{\xi}\big[S(\theta_c; \mathcal{T}_k, \mathcal{X}_k)\big] - S(\theta_0; \mathcal{T}_k, \mathcal{X}_k)\Big), \label{eq:retention}
\end{align}
so that $R(c)<0$ indicates forgetting.

\textbf{Objective.} A model-based remedy is a fixed configuration $f$ in a set $\mathcal{F}\subset\mathcal{C}$, with naive fine-tuning as the null remedy. The remedy that best balances learning and retention can vary by task. We seek the configuration that maximizes retention while learning at least as well as the best fixed remedy $f^\star\in\mathcal{F}$ for that task. Formally,
\begin{equation}
  c^{\dagger} = \operatorname*{arg\,max}_{c\in\mathcal{C}}\ R(c) \quad \text{s.t.}\quad G(c) \ge G(f^\star).
  \label{eq:objective}
\end{equation}
We cannot optimize this objective directly. Measuring $G$ and $R$ requires final training with several seeds and evaluation rollouts. The space $\mathcal{C}$ mixes discrete and continuous choices, and we can train only a few candidates per task.

\textbf{Estimated problem.} We score each candidate with a \emph{probe} using at most one training run with a fixed seed. The learning estimate $\hat G(c)$ measures the gain in success over the base policy on development states $\mathcal{X}_{\mathrm{dev}}$ disjoint from $\mathcal{X}_{\mathrm{test}}$. Using the policy's own training loss $\ell$ on retained demonstrations, we estimate forgetting without rollouts as
\begin{equation}
  \Delta L(c) = \mathbb{E}_{z\sim\mathcal{D}_{\mathrm{ret}}}\big[\ell(\theta_c; z) - \ell(\theta_0; z)\big],
  \label{eq:deltal}
\end{equation}
where $z$ is a training sample. A policy that reproduces the retained demonstrations worse than the base policy is expected to succeed on them less often, so $\Delta L$ serves as a surrogate for $-R$. Over a ledger $\mathcal{L}\subset\mathcal{C}$ of probed candidates that contains $\mathcal{F}$, the estimated problem is
\begin{equation}
  c^\star = \operatorname*{arg\,min}_{c\in\mathcal{L}}\ \Delta L(c) \quad \text{s.t.}\quad \hat G(c)\ge \hat G(f^\star).
  \label{eq:rule}
\end{equation}
The ledger includes $f^\star$, which meets the constraint, so a solution always exists. By construction, $c^\star$ is never estimated to learn less or forget more than $f^\star$. With the floor $\hat G(f^\star)$ fixed, adding candidates cannot raise $\Delta L(c^\star)$. If $\hat G$ and $\Delta L$ rank candidates in $\mathcal{L}$ as $G$ and $-R$ do, respectively, $c^\star$ solves the original constrained problem on $\mathcal{L}$. We therefore evaluate the estimates by correlating within-task ranks.

\textbf{Model+agentic decomposition.} The selection rule leaves open which candidates enter $\mathcal{L}$. The ledger grows in rounds,
\begin{equation}
  \mathcal{L}_{r+1} = \mathcal{L}_r \cup \mathcal{P}(\mathcal{L}_r), \qquad \mathcal{L}_0 = \mathcal{F},
  \label{eq:ledger}
\end{equation}
where the proposal operator $\mathcal{P}$ returns a few new candidates per round under a budget of probes. A purely model-based method stops at $\mathcal{L}_0$, and random search draws $\mathcal{P}$ at random. \method lets an LLM agent implement $\mathcal{P}$.

\section{\method: Agentic Configuration Selection}
\label{sec:method}

\begin{figure*}[t]
  \centering
  \includegraphics[width=\linewidth]{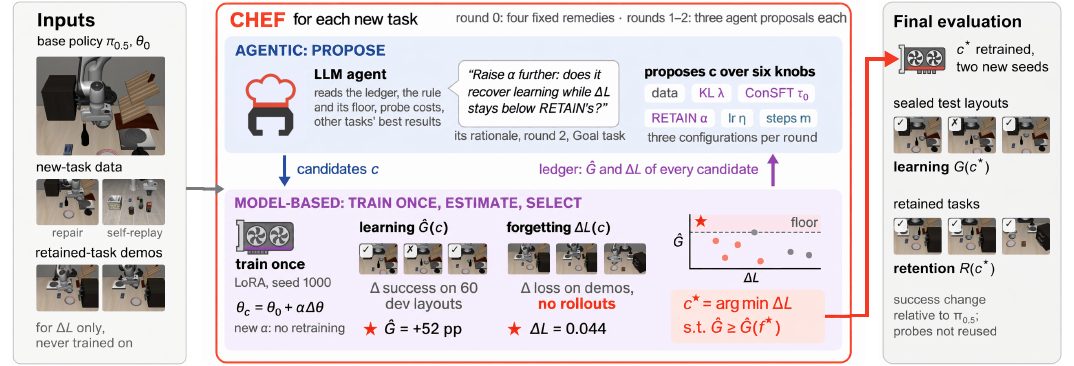}
  \caption{\method for one new task. The agent proposes configurations. Each is trained at most once, scored by $\hat G$ and $\Delta L$, and added to the ledger for the agent's next round. The rule selects $c^\star$, which is retrained and evaluated. Values from the Goal task. Rationale translated from Chinese.}
  \label{fig:method}
\end{figure*}

\method applies this selection rule to flow-matching VLA policies (Fig.~\ref{fig:method}). Its agentic layer proposes candidates. Its model-based layer defines the configuration space, handles training and scoring, and applies the rule. A \emph{search} runs both layers jointly on the three training tasks, so the agent sees the other tasks' results (Algorithm~\ref{alg:chef}).

\subsection{Configuration Space}
\label{sec:space}
A configuration $c$ sets six knobs: the \emph{data} (repair data only; repair data plus about 20\% self-replay frames; or a half-and-half mix of two repair programs), the \emph{KL anchor} weight $\lambda \in \{0\} \cup [0.05, 5]$, the \emph{ConSFT} initial temperature $\tau_0 \in \{\text{off}\} \cup [0.1, 10]$, the \emph{RETAIN} scaling $\alpha \in [0.1, 1]$, the learning rate $\eta \in [5\times10^{-5}, 5\times10^{-4}]$, and a step multiplier $m \in [0.5, 3]$ on a default of five epochs. Four knobs control self-replay~\cite{selfdemo}, the KL anchor~\cite{lwf}, ConSFT~\cite{consft}, and RETAIN~\cite{retain}. The learning rate and step multiplier set the strength of training. Naive fine-tuning uses repair data only, $\lambda=0$, ConSFT off, $\alpha=1$, $\eta=10^{-4}$, and $m=1$.

\pifive generates 50-step chunks of 7-D actions with a flow-matching action expert~\cite{pi0}. For an action chunk $x$ noised with $\epsilon$ at flow time $t$, the loss $\ell(\theta; x, \epsilon, t)$ is the squared error between the velocity predicted by $\theta$ and the target velocity, averaged over the action dimensions and over the chunk's steps before the episode ends. For a batch of $B$ samples, \method minimizes
\begin{equation}
  J(\theta) = \frac{1}{1+\lambda}\Big[\frac{1}{B}\sum_{b=1}^{B} w_b\,\ell(\theta; x_b, \epsilon_b, t_b) + \lambda A(\theta)\Big],
  \label{eq:objective-train}
\end{equation}
where $A(\theta)$ is the mean squared difference between the velocities predicted by $\theta$ and by $\theta_0$ for the same noisy chunks and flow times. We call this squared distance between velocity fields the KL anchor, after the output-matching term of Learning without Forgetting~\cite{lwf}. The factor $1/(1+\lambda)$ keeps the loss scale independent of $\lambda$. The weights $w_b = \exp(-\kappa\,\ell_b/\tau(s))$, computed on the detached loss with $\kappa=3$, implement ConSFT~\cite{consft}: high-loss samples, which demand the largest change from the base policy, are down-weighted early in training, and the temperature $\tau(s)$ rises from $\tau_0$ with the training step $s$ until the objective is plain fine-tuning ($w_b=1$ with ConSFT off). After training, RETAIN~\cite{retain} scales the low-rank (LoRA)~\cite{lora} update $\Delta\theta$, so that $\theta_c = \theta_0 + \alpha\,\Delta\theta$; a new $\alpha$ for an existing adapter therefore needs no retraining.

The fixed remedies $\mathcal{F}$ are naive and tuned SFT, a KL anchor ($\lambda=1$), and RETAIN ($\alpha=0.5$ throughout, typical on DROID in~\cite{retain}, which tunes $\alpha$ per LIBERO task). A prior $2\times2$ SFT grid favored $\eta=3\times10^{-4}$ and $m=2$ on subsets of our Spatial development layouts and the swap task's standard initial states.

\begin{algorithm}[t]
  \caption{\method search on the training tasks}
  \label{alg:chef}
  \small
  \begin{algorithmic}[1]
    \Require base policy $\theta_0$, fixed remedies $\mathcal{F}$; per task: $\mathcal{D}$, $\mathcal{D}_{\mathrm{ret}}$, $\mathcal{X}_{\mathrm{dev}}$
    \For{each task}
      \State probe every $f\in\mathcal{F}$; \ $\mathcal{L}_0\gets\mathcal{F}$
      \State $f^\star\gets$ least-$\Delta L$ remedy within 10\pp of the highest $\hat G$
    \EndFor
    \For{$r=1,\dots,\bar r$}
      \State the agent reads $\mathcal{L}_{r-1}$, the rule, and the costs, and proposes $n$ configurations per task; \ $\mathcal{L}_r\gets\mathcal{L}_{r-1}$
      \For{each task and each proposal $c$}
        \If{a probed adapter differs from $c$ only in $\alpha$}
          \State $\theta_c\gets\theta_0+\alpha\,\Delta\theta$ \Comment{no retraining}
        \Else
          \State train $\theta_c$ by Eq.~\eqref{eq:objective-train} with seed 1000
        \EndIf
        \State score $\hat G(c)$ and $\Delta L(c)$ (Eq.~\eqref{eq:deltal}); \ $\mathcal{L}_r\gets\mathcal{L}_r\cup\{c\}$
      \EndFor
    \EndFor
    \State per task: $c^\star\gets$ Eq.~\eqref{eq:rule} on $\mathcal{L}_{\bar r}$; retrain $c^\star$ with two new seeds
  \end{algorithmic}
\end{algorithm}

\subsection{Probes}
\label{sec:probes}
Each candidate is trained at most once, with its full schedule and seed 1000. A candidate that differs from a probed one only in $\alpha$ reuses its adapter, and a new adapter trained for $\alpha<1$ also enters the ledger unscaled. $\hat{G}(c)$ is the success rate on 60 development layouts minus that of $\theta_0$. To compute $\Delta L$, we form samples $z=(x,\epsilon,t)$ using eight frames per demonstration in $\mathcal{D}_{\mathrm{ret}}$ ($N = 1{,}104$, $1{,}120$, and $1{,}120$ samples for Spatial, Goal, and Object), and the noise $\epsilon$ and flow time $t$ are drawn once and shared by all candidates. With these common random numbers, differences in $\Delta L$ reflect the candidates' parameters, not the sampling of $\epsilon$ and $t$.

\subsection{Selection Rule}
\label{sec:rule}
We consider the fixed remedies whose learning estimates are within 10\pp of the best of the four and choose the one with the smallest $\Delta L$ as $f^\star$. This tolerance favors less forgetting when learning estimates are close. We set the \emph{learning floor} to $\hat G(f^\star)$ and select the candidate with the smallest $\Delta L$ among all ledger entries that meet the floor. All searches share round 0, which probes the four fixed remedies. Thus $f^\star$ is always tuned SFT for Spatial and RETAIN for Goal and Object.

\subsection{Agent Proposals}
\label{sec:agent}
In each of $\bar r=2$ rounds after round 0, the agent proposes $n=3$ new configurations per task. Its prompt describes the knobs and ranges, both estimates, and costs. A new training run costs 0.5--1.5 GPU-hours by default (3--4 at $m=3$) and a new $\alpha$ for an existing adapter costs about 0.2 GPU-hours. The prompt lists the task's ledger, each other task's top three candidates by $\hat G$, the round number, and the rule with its numeric floor. The agent returns JSON proposals with brief rationales, then names its choice. We call gpt-6.1-sol (OpenAI, accessed 27--30 Nov.\ 2026) via the Codex command line in a read-only sandbox with an empty working directory. The agent sees only its Chinese prompt. We did not record sampling temperature or reasoning effort. Each search uses nine LLM calls (six to propose, three to choose) totaling about 50k tokens.

\section{Experimental Setup}
\label{sec:experiments}

\textbf{Tasks and data.} We use three perturbed tasks from LIBERO-PRO~\cite{liberopro}, one from each of the LIBERO-Spa\-tial, -Goal, and -Object suites (\texttt{spatial\_swap\_0}, \texttt{goal\_\allowbreak{}swap\_1}, \texttt{object\_swap\_0}). In each, objects of a familiar scene swap places; the instruction is unchanged, but the base policy tends to move toward where the objects used to be. Repair data come from two programs, written by a coding agent, that monitor the base policy's rollouts in simulation. When the policy descends or closes its gripper at the wrong place, both use the simulator's object poses to grasp and lift the correct object, then hand control back. They also place the object at its destination: the first when the policy sets it down elsewhere, the second once it is held. Only successful episodes are kept. Each task's primary program, the one that repaired more failures on training layouts, yields 21--42 episodes, or about 3{,}000 frames. Each new task's self-replay pool contains successful base-policy rollouts on original LIBERO tasks outside its retained tasks' suites.

\textbf{Retained tasks and layouts.} Each new task has three tiers of retained tasks: (a) the original task in the same scene and layout; (b) two sibling tasks of the same suite that share the perturbed sub-skill, for Goal putting the bowl on the plate and on top of the cabinet; and (c) one task from another suite. Retention $R$ averages tiers (b) and (c), the tasks monitored during selection, each evaluated on LIBERO's 50 fixed initial states; their demonstrations form $\mathcal{D}_{\mathrm{ret}}$, and tier (a) is reported separately. Training excludes the current task's retained tasks. We compute $\Delta L$ on $\mathcal{D}_{\mathrm{ret}}$ without replaying it. One adapted policy serves all tasks without task identity or the per-task parameters allowed in lifelong-learning benchmarks~\cite{libero}. Because LIBERO's initial states differ by only a few centimeters, we widen the movable objects' start regions by 8\,cm on each side and sample layouts with LIBERO's placement sampler. Of 100 test seeds per task, those whose objects do not settle, tip over, leave the table, or already satisfy the goal are discarded, leaving 82, 74, and 94 test layouts for Spatial, Goal, and Object; the 60 development layouts per task come from other seeds. Each policy runs one episode from every test layout and every retained-task initial state, capped at 280 steps (300 for Goal). The base policy succeeds on 21, 15, and 22\% of the test layouts and on 97, 96, and 89\% of the retained-task initial states.

\textbf{Policy and training.} The base policy is the LeRobot checkpoint of \pifive~\cite{pi05} fine-tuned on the four LIBERO suites (\texttt{pi05\_libero\_finetuned\_v044}). We train LoRA adapters of rank 32 on every linear layer of the action expert, its action projections, and its time MLP, with the vision-language backbone frozen, using AdamW ($\beta = (0.9, 0.95)$, weight decay 0.01, gradient clipping at 1.0), batch size 16, 50 warm-up steps, and cosine decay, on NVIDIA A100 GPUs.

\textbf{Baselines.} We compare \method with the four fixed remedies, the best fixed remedy $f^\star$ chosen per task by the same probes and rule, and random search. Random search replaces the agent with random proposals under the same selection rule and with the same number of rounds and proposals per round. It draws the data option uniformly, $\eta$ log-uniformly, and $m$ uniformly. Each of $\lambda$ and $\tau_0$ is off with probability $1/2$ and otherwise log-uniform. It sets $\alpha$ to 1 with probability $1/2$ and otherwise samples it uniformly in $[0.1, 0.95]$. We report naive fine-tuning with self-replay as a descriptive control.

\textbf{Protocol and statistics.} Three \method searches and three random searches share round 0. We train selected configurations and baselines with seeds 2000 and 3000 and evaluate them on retained tasks and on test layouts held out until selections were final. We preregistered the hypotheses, rule, criteria, analysis code, and LLM but omitted full prompts. We average over three tasks and two seeds. We bootstrap layouts or initial states, pairing each configuration with the base. Single-configuration baselines use bootstrap and seed variance. We estimate search variance across \method runs or per task for random search. Conditional on tasks and round 0, we sum arm variances for 95\% confidence intervals (CIs) with Welch--Satterthwaite degrees of freedom. Primary hypothesis H1 requires both lower bounds above zero for \method versus naive fine-tuning. Secondary hypotheses H2 (versus the best fixed remedy) and H3 (versus random search, tested only if H2 holds) require lower bounds above zero for retention and above $-10$\pp for learning. This non-inferiority margin, fixed before the first experiment, equals the rule's tolerance. The preregistered labels are H0--H2. The first study set the floor at the best candidate's estimate minus 10\pp. Results versus the best fixed remedy were inconclusive (learning $+9$ \ci{-0.5}{+19}\pp, retention $+3$ \ci{-19}{+25}\pp). We then preregistered a rule with floor $\hat G(f^\star)$, wider $\alpha$ and $m$ ranges, and new test layouts. The prompt template changed only in the rule, its numeric floor, these ranges, and a cost example for $m=3$. We kept the LLM and reused all 50 LIBERO initial states per retained task. Amendments recorded during the first probe round, before we saw new results, made H1 primary partly because this comparison had favored \method post hoc in the first experiment. They cut searches per arm from four to three to meet the preregistered deadline and added a third-seed check, the replay control, and ablations. We release the main study's internal preregistrations (19 and 27 Nov.\ 2026, no third-party timestamps) and amendments with code, prompts, raw LLM outputs, and ledgers.

\textbf{Transfer and sequential learning.} We distill \method's nine selections into one recipe using the modal data option and median numeric settings (self-replay, $\lambda=0.1$, $\eta=10^{-4}$, $m=1$, $\alpha=0.6$). We test this recipe without search on three new tasks (\texttt{spatial\_swap\_7}, \texttt{goal\_swap\_4}, \texttt{object\_swap\_2}). We apply the H1 criteria against naive fine-tuning and the H2 criteria against tuned SFT and the best fixed remedy, selected per task by the same probes and rule. We learn the training tasks in orders A (Spatial, Goal, Object) and B (Object, Spatial, Goal). Stage $k$ trains a new adapter on the merged policy from stage $k-1$, also the KL and RETAIN reference. We retrain all arms (naive fine-tuning, naive fine-tuning with self-replay, and each task's most frequent \method configuration) without further search, using seeds 2000 and 3000 per order. In both replay arms, Goal training data included a self-rollout from an Object retention task. CIs are conditional on the two orders and omit covariance across tasks and orders. We report mean retention $R$ and the change in mean final success (ACC) from the base over all three tasks. Backward transfer (BWT) averages the first two tasks' changes in success from their own stage to the last. The preregistered criterion requires positive lower bounds for both ACC and retention differences versus naive, pooled over both orders.

\section{Results}
\label{sec:results}

\begin{figure*}[t]
  \centering
  \includegraphics[width=\linewidth]{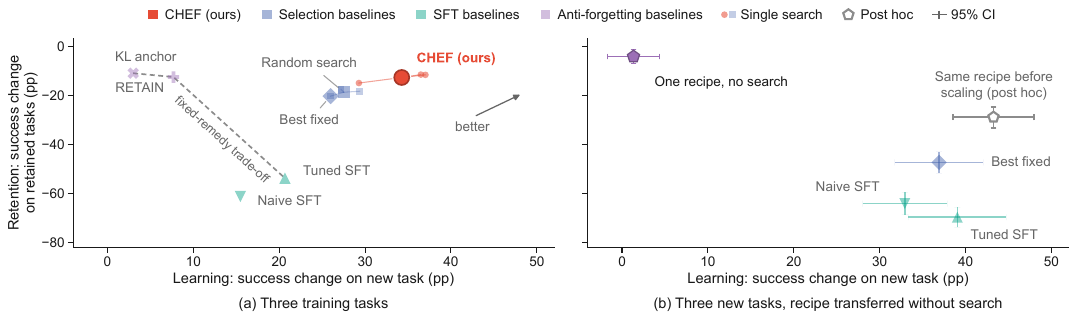}
  \caption{Learning and retention relative to \pifive (pp). (a) Large markers: means over three searches; small: single searches. (b) The recipe is distilled from \method's nine selections; bars: 95\% CIs; hollow: before RETAIN scaling (post hoc).}
  \label{fig:tradeoff}
\end{figure*}

\begin{table}[t]
  \caption{Preregistered comparisons (pp, 95\% CIs)}
  \label{tab:main}
  \centering
  \fontsize{7.75}{9.3}\selectfont
  \setlength{\tabcolsep}{0pt}
  \begin{tabular*}{\columnwidth}{@{\extracolsep{\fill}}l r@{\,}l r@{\,}l c@{}}
    \toprule
    Comparison & \multicolumn{2}{c}{Learning} & \multicolumn{2}{c}{Retention} & \makecell{Criteria\\met} \\
    \midrule
    \multicolumn{6}{@{}l}{\emph{Three training tasks}} \\
    H1 (primary): \method $-$ naive   & $+19$ & \ci{+10}{+28} & $+48$ & \ci{+42}{+54} & \cmark \\
    H2: \method $-$ best fixed        & $+8$  & \ci{-1}{+17}  & $+8$  & \ci{+2}{+13}  & \cmark \\
    H3: \method $-$ random search     & $+7$  & \ci{-2}{+15}  & $+6$  & \ci{+1}{+11}  & \cmark \\
    Most frequent$^{b}$ $-$ naive, 3 seeds & $+24$ & \ci{+17}{+30} & $+49$ & \ci{+45}{+54} & \cmark \\
    \method $-$ test-selected fixed$^{c}$ & $+6$ & \ci{-3}{+15} & $+6$ & \ci{+1}{+12} & \na \\
    \midrule
    \multicolumn{6}{@{}l}{\emph{Sequential learning, two orders pooled}} \\
    Seq.\ \method $-$ seq.\ naive     & $+35^{a}$ & \ci{+30}{+39} & $+47$ & \ci{+43}{+51} & \cmark \\
    \midrule
    \multicolumn{6}{@{}l}{\emph{Three new tasks, recipe transferred without search}} \\
    Recipe $-$ naive                  & $-32$ & \ci{-37}{-26} & $+60$ & \ci{+55}{+65} & \xmark \\
    Recipe $-$ best fixed             & $-36$ & \ci{-41}{-30} & $+43$ & \ci{+39}{+47} & \xmark \\
    Recipe $-$ tuned SFT              & $-38$ & \ci{-44}{-31} & $+65$ & \ci{+61}{+70} & \xmark \\
    \bottomrule
  \end{tabular*}

  \vspace{2pt}
  \parbox{\columnwidth}{\fontsize{7.75}{9.3}\selectfont Criteria: against naive, both lower bounds $>0$; otherwise, $>-10$\pp in learning and $>0$ in retention. Retention SEs of H2/H3: 2.6/2.3\pp (searches 1.1/1.6, layouts 2.0/1.4, seeds 1.2/1.0\pp; df 52/21). $^{a}$ACC. $^{b}$Each task's most frequent configuration (Table~\ref{tab:configs}). $^{c}$Post hoc: fixed remedy selected by the rule from the test results.}
\end{table}

\subsection{\method Learns More and Forgets Less}
\label{sec:main}
Naive fine-tuning gains 15\pp in learning but loses 61\pp in retention (Fig.~\ref{fig:tradeoff}(a)). The fixed remedies lie along a trade-off: tuned SFT gains 21\pp but loses 54\pp, whereas RETAIN and the KL anchor lose only 13 and 11\pp but gain only 8 and 3\pp. \method gains 34\pp and loses 13\pp: it keeps the retention of the conservative remedies and the learning of the aggressive ones. In absolute terms, mean new-task success rises from 19 to 54\% and retained-task success falls from 94 to 81\% (naive fine-tuning: 35 and 33\%). \method meets the primary hypothesis H1 with differences of $+19$\pp in learning and $+48$\pp in retention (Table~\ref{tab:main}), and each task's most frequent configuration meets it with a third training seed. Against the best fixed remedy (H2) and random search (H3), it also meets the preregistered criteria: its learning is non-inferior, with lower bounds of $-1$ and $-2$\pp (margin $-10$\pp), and its retention is higher by 8 and 6\pp. A post hoc comparison using test results to select the fixed remedy also gives similar differences.

The original task in the same scene (tier (a)) conflicts most directly with the new one, which gives the same instruction with the objects swapped: naive fine-tuning loses 75\pp there and \method 19\pp, and \method's differences from the best fixed remedy and random search are $+6$ \ci{-2}{+14} and $+3$ \ci{-2}{+9}\pp (preregistered as descriptive). The replay control does not change learning measurably ($0$ \ci{-6}{+7}\pp) and improves retention by $+23$ \ci{+17}{+29}\pp, about half the gain of \method's most frequent configurations, which exceed the control by $+21$ \ci{+14}{+28}\pp in learning and $+26$ \ci{+21}{+32}\pp in retention.

\begin{table}[t]
  \caption{Per-task learning / retention (pp)}
  \label{tab:configs}
  \centering
  \fontsize{8.5}{10.2}\selectfont
  \setlength{\tabcolsep}{0pt}
  \begin{tabular}{@{}>{\raggedright\arraybackslash}p{0.40\columnwidth}*{3}{>{\centering\arraybackslash}p{0.20\columnwidth}}@{}}
    \toprule
    Method & Spatial & Goal & Object \\
    \midrule
    Naive SFT & $+38$/$-70$ & $+20$/$-64$ & $-12$/$-50$ \\
    Tuned SFT & \cellcolor{npgnavy!10}$+65$/$-47$ & $+7$/$-70$ & $-11$/$-45$ \\
    KL anchor & $+21$/$-23$ & $-10$/$-8$ & $-2$/$-3$ \\
    RETAIN    & $+10$/$-24$ & \cellcolor{npgnavy!10}$+22$/$-8$ & \cellcolor{npgnavy!10}$-10$/$-6$ \\
    \midrule
    \rowcolor{chefred!8}
    \textbf{\method, most frequent} & $+72$/$-34$ & $+36$/$0$ & $+3$/$-1$ \\
    \method, mean of 3 & $+71$/$-34$ & $+32$/$-2$ & $+1$/$-1$ \\
    Random search, mean of 3 & $+67$/$-44$ & $+22$/$-8$ & $-6$/$-4$ \\
    \bottomrule
  \end{tabular}

  \vspace{2pt}
  \parbox{\columnwidth}{\fontsize{8.5}{10.2}\selectfont Means of two seeds (each within 4.3\pp); mean of 3: over three searches' selections. Blue: best fixed remedy $f^\star$. Most frequent: selected most often (ties: the earliest).}
\end{table}

\subsection{No Fixed Remedy Fits Every Task}
\label{sec:pertask}
Per task, the fixed remedies rank differently on the three object-swap tasks (Table~\ref{tab:configs}). Tuned SFT learns Spatial best ($+65$\pp) but learns little and forgets most on Goal ($+7$/$-70$\pp). RETAIN learns Goal best among the fixed remedies while keeping most retained skills ($+22$/$-8$\pp), yet learns little on Spatial ($+10$\pp). On Object, no remedy improves the new task, possibly because its repair data teach little, and the KL anchor and RETAIN mainly limit the damage; per-task differences may thus also reflect the repair data. \method's most frequent selections differ accordingly, and no single remedy appears in all three; unnamed knobs keep the settings of naive fine-tuning. On Spatial, \method adds self-replay and a light KL anchor ($\lambda=0.1$) to three times the default learning rate and 2.5 times as many steps; the anchor and replay appear to let it train more aggressively than any fixed remedy while forgetting less than tuned SFT. On Goal, it combines self-replay with moderate RETAIN scaling ($\alpha=0.6$) and learns $+36$\pp with no loss in retention. On Object, it pairs the KL anchor ($\lambda=1$) with strong interpolation toward the base ($\alpha=0.3$) on the repair data alone and mainly avoids damage, losing 1\pp in retention against 50\pp for naive fine-tuning. Two of the three searches selected the same configuration on Spatial and on Goal, the third Spatial selection lacks only the anchor, and on Object all three paired $\lambda=1$ with $\alpha$ from 0.2 to 0.3.

\begin{figure*}[t]
  \centering
  \includegraphics[width=\linewidth]{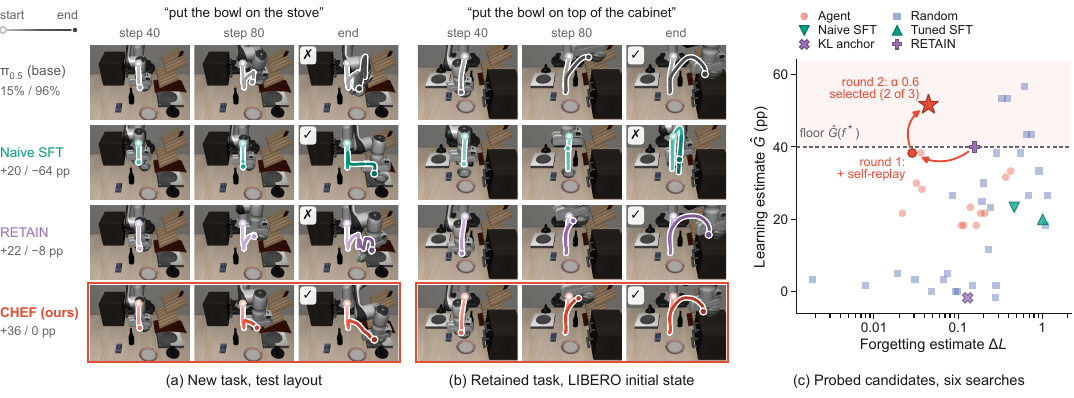}
  \caption{Case study on the Goal task. (a, b) Rollouts at steps 40 and 80 and at the end; left: base success rates and changes in learning / retention (pp). (c) Candidates of all six searches; arrows: path of two agent searches from RETAIN to the selection (star).}
  \label{fig:case}
\end{figure*}

\subsection{Case Study: The Goal Search}
\label{sec:case}
Fig.~\ref{fig:case} follows the search on Goal. In the episodes shown in panels (a) and (b), \pifive fails the new task. Naive fine-tuning solves it but fails the retained task. RETAIN succeeds only on the retained task, and \method solves both. The ledger in panel (c) shows how the search found this configuration. RETAIN's learning estimate, $\hat G=+40$\pp, sets the floor. In round 1, the agent added self-replay to RETAIN's interpolation: $\Delta L$ fell from 0.16 to 0.028, but $\hat G=+38$\pp missed the floor. In round 2, it rescaled this adapter without retraining, trying $\alpha$ from 0.45 to 0.6 (rationale in Fig.~\ref{fig:method}); $\alpha=0.6$ reached $\hat G=+52$\pp at $\Delta L=0.044$, and the rule selected this candidate. It thus combines two remedies at a strength tuned across rounds. The third agent search kept RETAIN, as did all three random searches, whose other candidates above the floor all had $\Delta L\ge0.33$.

On Spatial, every rationale named a mechanism, such as self-replay with 2.5 times as many steps ``to roughly compensate for the dilution of the repair data by replay'' (translated).

\subsection{What the Agent Contributes}
\label{sec:contrib}
The agent contributes the candidates; the choice it names is recorded but not used. Its proposals cleared the learning floor about as often as random ones (24 and 25 of 54), but every agent proposal above the floor also had a lower $\Delta L$ than the best fixed remedy, against 7 of the 25 random ones. The selection therefore replaced $f^\star$ in 8 of the 9 task--search pairs with the agent and in 3 of 9 with random search. Most agent proposals were the cheaper kind listed in the prompt: 11 of 18 per search rescaled $\alpha$ of an existing adapter; every random proposal required training. With the same number of proposals, successful probes in rounds 1--2 cost 13.1--14.6 GPU-hours per \method search and 34.2--49.6 per random search, about a third; both arms scored candidates on the same 60 development layouts, so the saving is in training. The second experiment's successful jobs used 236 GPU-hours, reusing round-0 probes and adapters of the fixed remedies and repeated configurations from the first. On hardware, a search would still need repair data, a training run per new adapter, and 60 development rollouts per candidate; $\Delta L$ replaces its 150 retained-task rollouts. Each search pooled three tasks; we did not test single-task searches, without other tasks' entries, or non-LLM proposers that sweep $\alpha$ or edit the best candidate.

\begin{figure}[t]
  \centering
  \includegraphics[width=\linewidth]{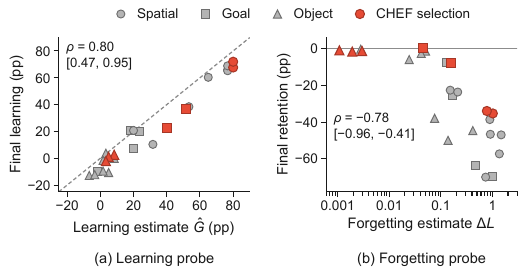}
  \caption{Probe estimates against the final results of 25 configurations (post hoc); marker shape: task. $\rho$: Spearman correlation of within-task ranks, pooled over tasks; 95\% CIs from resampling configurations within each task.}
  \label{fig:probes}
\end{figure}

\subsection{Probe Estimates and Ablations}
\label{sec:estimates}
Offline loss and rollout success can disagree~\cite{robomimic}. We compared probes and final results post hoc for all 25 configurations with both (Fig.~\ref{fig:probes}). $\hat G$ ranks final learning with Spearman $\rho=0.80$ \ci{0.47}{0.95}. $\Delta L$ ranks final retention with $\rho=-0.78$ \ci{-0.96}{-0.41} and retention on tier (a), whose demonstrations it never sees, with $\rho=-0.74$ \ci{-0.94}{-0.33}. Cross-correlations are small ($|\rho|\le0.30$). The two final seeds agree similarly ($\rho=0.82$ for learning, $0.87$ for retention). For 21 of 22 alternatives, the probe and final evaluation agree on whether $G(c)\ge G(f^\star)$. $\hat G$ exceeds $G$ for 22 of 25, with a mean gap of 8.5\pp overall ($+52$ versus $+36$\pp for the selected Goal configuration). We tested one base policy, \pifive fine-tuned on LIBERO, with high retained-task success. Its training data supplied $\mathcal{D}_{\mathrm{ret}}$. We used flow-matching loss on action chunks, LoRA on the action expert, and a frozen backbone. Full fine-tuning and autoregressive VLAs remain untested.

We retrained each task's most frequent configuration without one component (preregistered secondary analyses). Removing all anti-forgetting knobs (self-replay, KL anchor, ConSFT, RETAIN) lowers mean retention by 42 \ci{36}{47}\pp and mean learning by 12 \ci{6}{18}\pp, so in the selected configurations these knobs improved both. Resetting the learning rate and steps, which changes only Spatial's, lowers its learning by 26 \ci{15}{37}\pp and its retention by 20 \ci{10}{31}\pp, so the aggressive settings also improved both. Averaging the loss over all 50 steps of each chunk, as \pifive does, changes neither measurably (learning $+2$ \ci{-2}{+6}, retention $-2$ \ci{-6}{+2}\pp).

\begin{figure}[t]
  \centering
  \includegraphics[width=\linewidth]{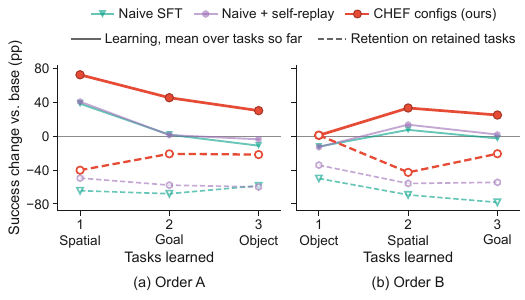}
  \caption{Sequential learning in two task orders: success change relative to \pifive after each stage.}
  \label{fig:s2}
\end{figure}

\subsection{Per-Task Configurations Support Sequential Learning}
\label{sec:sequential}
With each task's \method configuration, ACC after three tasks is $+35$\pp higher and retention $+47$\pp higher than with naive fine-tuning, pooled over the two orders (Table~\ref{tab:main}). Naive fine-tuning largely overwrites the previous task: in order A, its mean learning over the tasks so far drops from $+38$ to $+2$\pp when it learns Goal (Fig.~\ref{fig:s2}(a)), and its Spatial gain alone from $+38$ to $-20$\pp. With \method's configurations, the mean is $+46$\pp after Goal and $+30$\pp after Object, and the Spatial gain alone falls from $+73$ to $+46$ and $+45$\pp. Final retention is $-22$ and $-21$\pp in the two orders, against $-58$ and $-78$\pp for naive fine-tuning; self-replay alone helps little (ACC $+6$, retention $+11$\pp over naive). Backward transfer (descriptive, as preregistered) is $-13$/$-21$\pp (orders A/B) with \method's configurations and $-39$/$-21$\pp with naive fine-tuning, similar in B, where neither arm learns the first task, Object.

\subsection{A Distilled Recipe Barely Learns New Tasks}
\label{sec:transfer}
The recipe distilled from \method's nine selections barely changes the policy on three new tasks: its learning changes by $+1$ \ci{-2}{+4}\pp and its retention by $-4$ \ci{-7}{-1}\pp (Fig.~\ref{fig:tradeoff}(b)), and all three preregistered comparisons fail on learning (Table~\ref{tab:main}). An exploratory analysis after unblinding examined the recipe's adapter before RETAIN scaling, which the pipeline had already trained and evaluated. Before scaling, the recipe improves on naive fine-tuning by $+10$ \ci{+4}{+17}\pp in learning and $+35$ \ci{+30}{+41}\pp in retention; scaling changes its learning by $-42$ \ci{-47}{-36}\pp. The recipe's remedies (self-replay and a KL anchor) thus transferred, whereas its interpolation strength did not. Unscaled, the recipe reached $+43$/$-29$\pp, against $+37$/$-47$\pp for the best fixed remedy.

\section{Conclusion}
\label{sec:conclusion}
Post-training \pifive on new object-swap tasks behaved as a per-task configuration problem. The ranking of fixed remedies varied by task, most clearly between Spatial and Goal. \method addresses it with a model+agentic paradigm: an LLM agent composes configurations from established remedies, and model-based estimates, with forgetting computed from the policy's own loss without rollouts, select among them under a fixed rule. In preregistered tests, \method learned more and forgot less than naive fine-tuning; against the best fixed remedy, selected by the same probes, and random search, its learning was non-inferior and its retention higher, at about a third of the random search's probe compute; and its per-task configurations improved sequential learning over naive fine-tuning. A recipe distilled from them transferred its remedies to new tasks but not its interpolation strength (exploratory), suggesting that remedies can be shared while their strengths are chosen per task. New remedies can enter as further knobs without changing the rule. \method assumes stored demonstrations of the tasks to retain, as are available when these tasks come from the policy's own training data. Natural next steps are real-robot tasks, where retained-task rollouts cost most, longer task sequences, and other policies and LLMs; the estimates could also guide the agent's data collection.

\bibliographystyle{IEEEtran}
\bibliography{refs}

\end{document}